%% file: meet_rag_anything_mvp_v03_2026.tex
\documentclass[twocolumn]{article}
\usepackage{graphicx}
\usepackage{url}
\usepackage{amsmath}
\usepackage{amssymb}
\usepackage{amsfonts}
\usepackage{xcolor}
\usepackage{array}
\usepackage{float}
\usepackage{booktabs}
\usepackage{geometry}
\usepackage{hyperref}
\usepackage{authblk}
\usepackage{enumitem}
\usepackage{algorithm}
\usepackage{algpseudocode}
\usepackage{tikz}
\usetikzlibrary{arrows.meta,positioning}

\title{Revisiting Project Experience for Organizational Learning:
A Temporally Constrained Multimodal Retrieval Framework}
\author{Takato Yasuno}
\affil{Yachiyo Engineering Co., Ltd., Tokyo, Japan\\
\texttt{tkt-yasuno@yachiyo-eng.co.jp}}
\date{}

\begin{document}
\maketitle

\begin{abstract}
Recorded technical meetings contain spoken accounts of practical experience
alongside diagrams, photographs, and shared design documents. Making such
material searchable requires more than producing plausible answers: a
prototype must preserve source identity, respect the time at which evidence
becomes available, and distinguish retrieved identifiers from semantically
valid support. This paper specifies a prototyping methodology for locally
executed, incremental multimodal meeting retrieval-augmented generation
(RAG). Its contributions are a provenance-preserving conversion of utterances
and representative screen frames; a checkpointed comparison between a
transcript-only LightRAG condition and a direct-image RAG-Anything condition;
and a reference-freeze and bounded-evidence review protocol that separates
provisional AI-only assessment from human confirmation. The case study
covers two chronological meeting snapshots of one repair-design project and
five fixed organizational-experience questions. Graph growth,
identifier-based retrieval coverage, citation existence, source support,
perspective fit, and abstention appropriateness are treated as distinct
observations. The pilot uses AI references and AI ratings only;
expert-reviewed gold sets are future work. The completed prototype exposed
low identifier coverage, unresolved factual support, and context truncation
despite successful execution. A separately validated experience synthesis
over the five questions produced one evidence-linked candidate and four
unknown outputs; these are feasibility observations, not evidence of
improved retrieval or organizational learning. Local model execution,
bounded context use, validated candidate extraction, and explicit failure
recovery support reproducibility without exporting meeting material. No
retrieval-quality improvement or practical benefit is claimed.
\end{abstract}


\section{Introduction}
\label{sec:introduction}
Technical meetings can document not only decisions but also the experience
underlying them: observations made during field surveys, remembered failures,
interpretations of design standards, and arguments linking damage to repair
actions. Such experience is distributed across utterances and visual
material. A transcript alone may omit what a speaker points to on screen,
whereas a frame alone may not explain why a particular engineering judgment
was made.

Retrieval-augmented generation provides a mechanism for consulting an
external evidence collection rather than relying solely on model
parameters~\cite{lewis2020rag}. Graph-based indexing can additionally represent
entities and relations~\cite{guo2024lightrag}. Neither mechanism, however,
establishes that a generated answer accurately represents the recorded
discussion. A larger graph is not necessarily a better record of experience,
and an existing citation is not necessarily a supporting citation.

The purpose of this prototype, a minimum viable product designated
MVP v0.1, is therefore methodological: to establish a
small, inspectable chain from meeting assets to incremental graph snapshots,
retrieved material, and separately reviewed answers. The prototype adapts
RAG-Anything~\cite{guo2025raganything} to prepared meeting utterances and
screen frames rather than introducing a new graph-learning algorithm.
Its intended contributions are:
\begin{enumerate}[leftmargin=*]
  \item A source-identified conversion procedure that retains short
  utterances and resolves candidate frames to deduplicated representatives.
  \item A chronological, checkpointed comparison that keeps the
  pre-second-meeting and post-second-meeting retrieval states separate.
  \item An evaluation protocol separating provisional AI references and
  ratings from human-confirmed evidence and judgments.
  \item A local execution and audit procedure that records configuration,
  model identity, context use, retries, and incompatible resume conditions.
  \item A prototype extension for bounded split-evidence judging and
  separately provenance-checked experience synthesis over the fixed probes.
\end{enumerate}
These are design and implementation contributions. The results below for
one repair-design project (hereafter PJ01; Section~\ref{sec:setup})
demonstrate operational feasibility and expose limitations; they do not
establish performance improvements.

\section{Related Work}
\label{sec:related-work}
Figure~\ref{fig:retrospective} connects two retrospective views of a
project: experience accessible after $M_1$ and the project-wide record
accessible after $M_2$. We situate this design through four complementary
literature strands. This is a focused narrative review, not an exhaustive
systematic review or evidence that the combined design is unprecedented.

\subsection{Reviewing industrial and organizational experience}
Quality management distinguishes controlling established processes from
learning under uncertainty. Sitkin et al.~\cite{sitkin1994control} make
this distinction explicit, motivating a retrospective that asks about
judgment and learning rather than merely counting recorded activities.
For project organizations, Schindler and
Eppler~\cite{schindler2003harvesting} distinguish process-based debriefing
from documentation-based representations of lessons. Eken
et al.~\cite{eken2020lessons} implement a lessons-learned process and a
web-based tool for capturing, storing, and disseminating construction
project knowledge.

Design review is a particularly close precedent. Huet
et al.~\cite{huet2007reviews} analyze engineering review transactions,
including decisions, actions, rationale, and lessons, and examine
information lost in formal records. This supports inspecting original
discussion rather than treating minutes as a complete account.
For equipment maintenance, Jardine et al.~\cite{jardine2006maintenance}
review condition-based diagnostics and prognostics; for structures,
Frangopol et al.~\cite{frangopol2004lifecycle} review probabilistic
life-cycle performance and maintenance models. These maintenance
approaches concern asset condition and intervention decisions, not
retrieval of meeting experience, but illustrate why an observation, its
interpretation, and its decision context should remain distinguishable.

Argote and Miron-Spektor~\cite{argote2011learning} frame organizational
learning as an interaction between experience and context that creates
knowledge. Accordingly, the two views in Figure~\ref{fig:retrospective}
are designed to recover context-qualified experience for human review.
They do not measure an organization's learning merely by the size of
its stored graph or replace engineering design checks and maintenance
judgment.

\subsection{DIKW and knowledge discovery from experience}
The data--information--knowledge--wisdom (DIKW) framework offers a
vocabulary for distinguishing records from interpretation and judgment.
Rowley~\cite{rowley2007wisdom} reviews representations of the hierarchy
and the limited agreement about transformations between its levels.
Zins~\cite{zins2007conceptual} documents substantial variation in
definitions of data, information, and knowledge. DIKW is therefore used
here as an organizing lens, not as a universally agreed measurement
scale. Frick{\'e}~\cite{fricke2009critique} criticizes the hierarchy's
logical and methodological foundations, while
Tuomi~\cite{tuomi1999data} argues that the production of structured data
already presupposes knowledge. Neither view supports an automatic
promotion from more stored data to more useful knowledge.

Organizational knowledge creation also requires interpretation.
Nonaka~\cite{nonaka1994dynamic} emphasizes interaction between tacit and
explicit knowledge; a transcript or extracted relation cannot by itself
capture this entire process. Alavi and
Leidner~\cite{alavi2001knowledge} review knowledge-management processes
and the supporting role of information systems. In knowledge discovery,
Fayyad et al.~\cite{fayyad1996discovery} distinguish algorithmic pattern
extraction from the broader process that includes preparation,
evaluation, and interpretation.

In this prototype, utterances and frames are source records, indexed
descriptions are information representations, and generated experience
propositions remain candidates until checked against original evidence.
The experience increment proposed in
Section~\ref{sec:experience-increment} counts supported, context-qualified
units recovered under fixed questions. It is not a measurement of all
organizational knowledge, tacit knowledge conversion, wisdom, or improved
decision quality. Figure~\ref{fig:retrospective} separates this proposed
semantic assessment from graph growth precisely to avoid conflating
these levels.

\subsection{From speech records to actionable information}
Speech recognition provides access to recorded conversation.
Whisper~\cite{radford2023whisper} demonstrates large-scale weakly
supervised speech recognition, but transcription is not equivalent to
recovering the rationale of a technical decision. QMSum introduces
query-based meeting summarization with relevant-span
selection~\cite{zhong2021qmsum}; MeetingBank aligns meeting transcripts
with professionally written minutes~\cite{hu2023meetingbank}.
These resources ground the study of selective information compression.
Purver et al.~\cite{purver2007action} instead detect action-item
subdialogues and extract task descriptions, illustrating a more
structured conversion of utterances into actionable information.

Related industrial work connects conversation with customer needs and
operational outcomes. Griffin and Hauser~\cite{griffin1993voice} study
the identification, structuring, and prioritization of customer needs
from the voice of the customer, including interview transcripts. This
is a precedent for interpreting expressed needs, not a modern ASR or
meeting-RAG evaluation. Brynjolfsson
et al.~\cite{brynjolfsson2025work} provide field evidence on generative-AI
assistance and productivity in customer support. Their setting is not
the retrospective meeting experiment studied here, and their measured
benefits cannot be transferred to this prototype.

The present task is narrower than demonstrating customer-insight or
productivity gains, but broader than producing a general meeting summary:
fixed experience-oriented questions retrieve utterances and visual
evidence from the admissible project history. Human review checks
support and perspective fit. No new ASR benchmark, automatic task
execution, customer-needs validation, or productivity measurement is
included in MVP v0.1.

\subsection{Temporal analysis of meeting data}
Temporal meeting research operates at several distinct scales.
Within meetings, Galley et al.~\cite{galley2003segmentation} combine
lexical, linguistic, and acoustic cues for discourse segmentation.
Purver et al.~\cite{purver2006topics} jointly model topic segmentation
and identification in multiparty discourse. These approaches analyze
ordered discussion rather than an unordered bag of statements.
Lehmann-Willenbrock et al.~\cite{lehmann2013sequential} apply lag
sequential analysis to procedural meeting communication, examining
patterns between successive behaviors. At a longer horizon,
Kauffeld and Lehmann-Willenbrock~\cite{kauffeld2012meetings} relate coded
meeting interaction to team outcomes and later organizational success;
these associations are not evidence of a causal benefit from RAG.
The ELITR Minuting Corpus~\cite{nedoluzhko2022elitr} supplies technical
project-meeting transcripts and independently written minutes, providing
a related resource for studying what participants retain in a meeting
record. Corpus availability alone does not impose the evidence cutoffs
required for a staged retrospective.

Our temporal unit is the meeting-end evidence snapshot, not an estimated
topic transition, a behavioral lag, or a forecast of project performance.
Figure~\ref{fig:retrospective} asks what can be supported at each cutoff:
$M_2$ must be unavailable to the $M_1$ retrospective even when both
recordings exist at evaluation time. Kapoor and
Narayanan~\cite{kapoor2023leakage} document leakage as a general threat
to machine-learning evaluation; this motivates explicit availability
constraints, without treating their study as meeting-specific evidence.
Section~\ref{sec:temporal} applies those constraints to the graph,
retrieval context, reference evidence, and supported answer claims.
With only two checkpoints, the proposed experiment is an
availability-constrained comparison, not a statistical time-series
analysis or a study of long-run learning dynamics.

\subsection*{Synthesis and technical scope}
The methodological focus is the combination of source-grounded
industrial retrospection, cautious interpretation of knowledge
discovery, multimodal evidence access, and explicit temporal cutoffs.
Figure~\ref{fig:retrospective} makes the evaluation distinction concrete:
structural graph increments and human-validated experience increments
are separate quantities, neither of which alone demonstrates better
engineering decisions.

The present work uses RAG as an evidence-access architecture, without
retraining the original RAG model of Lewis et al.~\cite{lewis2020rag}.
LightRAG combines graph structures with retrieval over entities, relations,
and text~\cite{guo2024lightrag}; here, separate installations supply the
text-only and image-indexed conditions. RAG-Anything provides multimodal
content ingestion~\cite{guo2025raganything}; this prototype uses its direct
text/image interface instead of parsing entire recordings as documents.
BGE-M3 supplies the shared text embeddings~\cite{chen2024m3}; the prototype
uses the dense vectors returned by the local embedding endpoint, not all
retrieval modes described in that work.

An earlier, unpublished Cross-Meeting RAG study by the author (the
predecessor) motivates five perspectives on organizational experience:
past success and failure, current field experience, quality-defining
judgments, inherited standard processes, and damage--cause--repair
reasoning. This study uses those perspectives as fixed probes, without
using the earlier results as evidence or replicating the full
cross-project retrieval method.

\section{Problem Formulation}
\label{sec:formulation}
Consider a project with chronologically ordered meetings
$M_1,\ldots,M_T$. Meeting $M_t$ provides utterances $U_t$ and candidate
screen frames $F_t$. An \emph{utterance} is one transcribed speech segment
with a source ID, time interval, speaker label, and normalized ASR text.
It need not be a complete sentence or speaker turn. A \emph{conversation}
is the broader exchange of successive utterances. Speaker labels come
from diarization and do not verify personal identity. The visual collection
contains deduplicated representative images $I_t$ and links from candidate
frames to their representatives.

At stage $t$, the admissible project history is
\begin{equation}
  H_t=\{M_1,\ldots,M_t\}.
  \label{eq:history}
\end{equation}
Two conditions $c\in\{\mathrm{T},\mathrm{V}\}$ construct graph-backed
indices $G_t^c$: condition T uses normalized ASR text; condition V additionally
ingests the representative images. Their incremental update is written
abstractly as
\begin{equation}
  G_t^c=\mathcal{B}_c(G_{t-1}^c,D_t^c),
  \label{eq:update}
\end{equation}
where $D_t^c$ is the condition-specific input. Equation~\ref{eq:update}
does not imply monotone node identities, factual correctness, or parameter
learning. Entity merging and library-specific processing can change the
resulting representation.

For question $q$, retrieval and generation yield
\begin{equation}
  (R_{tq}^c,A_{tq}^c)=\mathcal{Q}_c(G_t^c,q),
  \label{eq:query}
\end{equation}
where $R_{tq}^c$ is the returned ordered chunk list and $A_{tq}^c$ is the
answer from that same query execution. A separately reviewed reference
entry $E_{tq}$ contains a presence label and, when available, source IDs.
The evaluation asks whether relevant evidence is returned and whether
answers are supported, rather than assuming either from graph size.
Equation~\ref{eq:history} defines the admissible history, while
Equation~\ref{eq:query} keeps retrieval and answer generation coupled.

MVP v0.1 instantiates $T=2$. Stage 1 is a retrospective view immediately
after the first meeting; stage 2 is a project-to-date view after both
meetings. These views do not predict later meeting content or establish
cross-project transfer or suitability for future design advice.

\subsection{Temporal admissibility of retrospective inference}
\label{sec:temporal}
\begin{figure*}[t]
\centering
\input{figures/Fig_Meet_Retrospective_Temporal}
\caption{Time-ordered project retrospectives: (a) prior-experience review
after $M_1$ uses $H_1=\{M_1\}$; (b) whole-project review after $M_2$
uses $H_2=\{M_1,M_2\}$ in this two-meeting case.
Only evidence available by each cutoff may inform its graph, retrieval,
and supported inference; future meetings are excluded.
We propose to evaluate graph increments and human-validated experience
increments separately, comparing ASR-only and image-informed conditions.
The present pilot reports graph increments and AI-provisional ratings;
the human-validated experience increment remains to be evaluated.
Graph growth alone is not experience gain.}
\label{fig:retrospective}
\end{figure*}
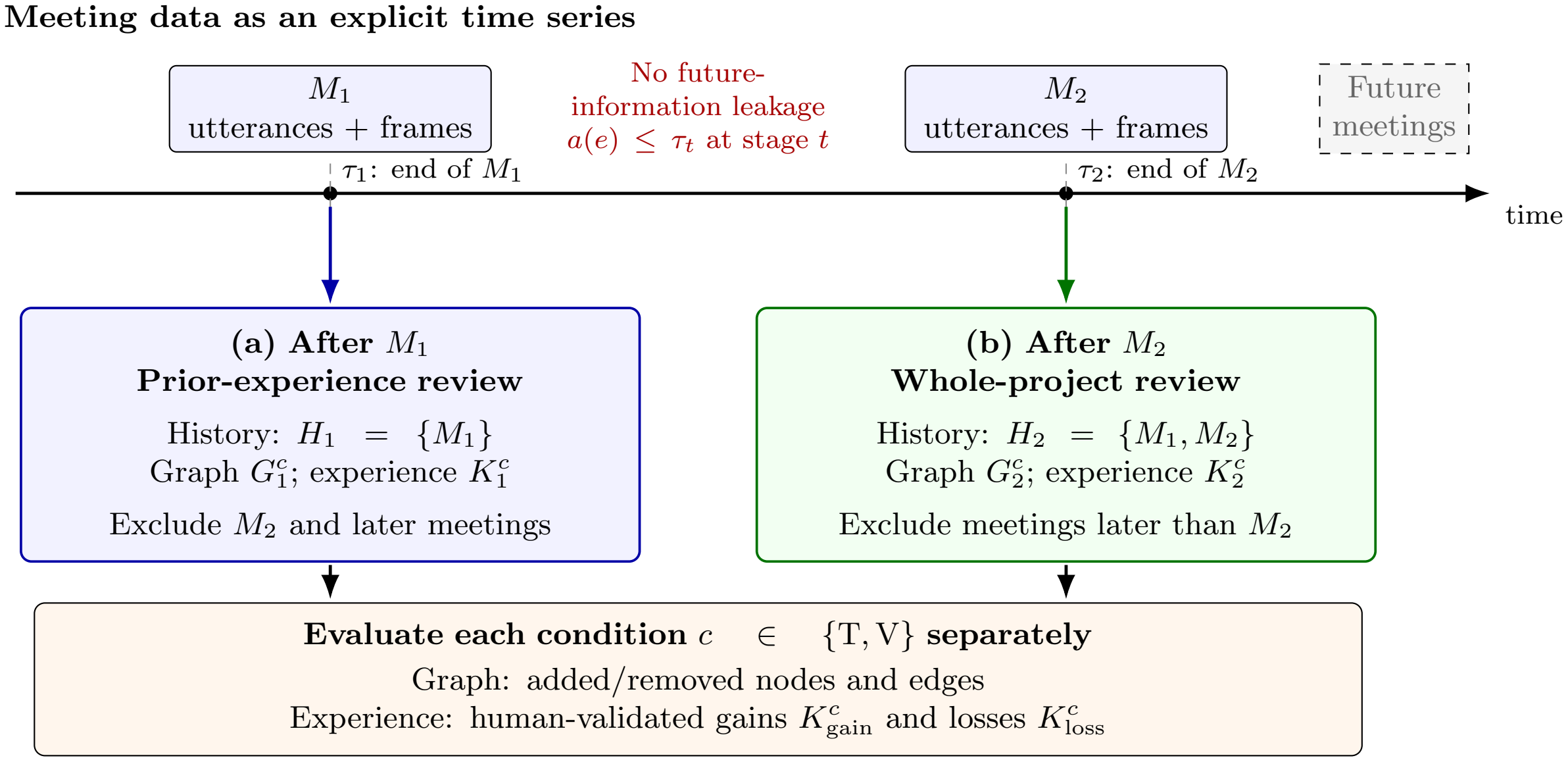

Meeting data are treated explicitly as a time-ordered evidence stream,
not as an unordered collection. Let $\tau_t$ be the end-of-meeting cutoff
and $a(e)$ the availability time of source item $e$. In this case study,
all items of $M_i$ become admissible at its meeting-end cutoff $\tau_i$;
within-meeting retrieval is not evaluated. For both conditions, the
following constraints apply:
\begin{equation}
\begin{aligned}
 \operatorname{src}(G_t^c)\cup
 \operatorname{src}(R_{tq}^c)\cup
 \operatorname{supp}(A_{tq}^c)&\subseteq H_t,\\
 a(e)&\leq\tau_t .
\end{aligned}
\label{eq:no-future}
\end{equation}
Here $\operatorname{src}$ returns source meetings and
$\operatorname{supp}$ denotes the meetings cited as evidential support;
the availability inequality applies to every source item used.
Equation~\ref{eq:no-future} prohibits later-meeting content in the
stage-specific graph, retrieval context, or evidential justification.
The answer at stage 1 must not use $M_2$ even if both meetings are
available when the retrospective experiment is executed.
Stage-specific reference evidence follows the same cutoff.
The graph snapshots enforce corpus separation, while source and human
checks assess compliance of generated claims. A pretrained model's prior
knowledge is not itself time-filtered; unsupported model inference must
not be represented as recorded project experience.
Figure~\ref{fig:retrospective} illustrates the two review perspectives
and the proposed evaluation of their increment.

\section{Methodology}
\label{sec:method}
\begin{figure*}[t]
\centering
\includegraphics[width=\textwidth]{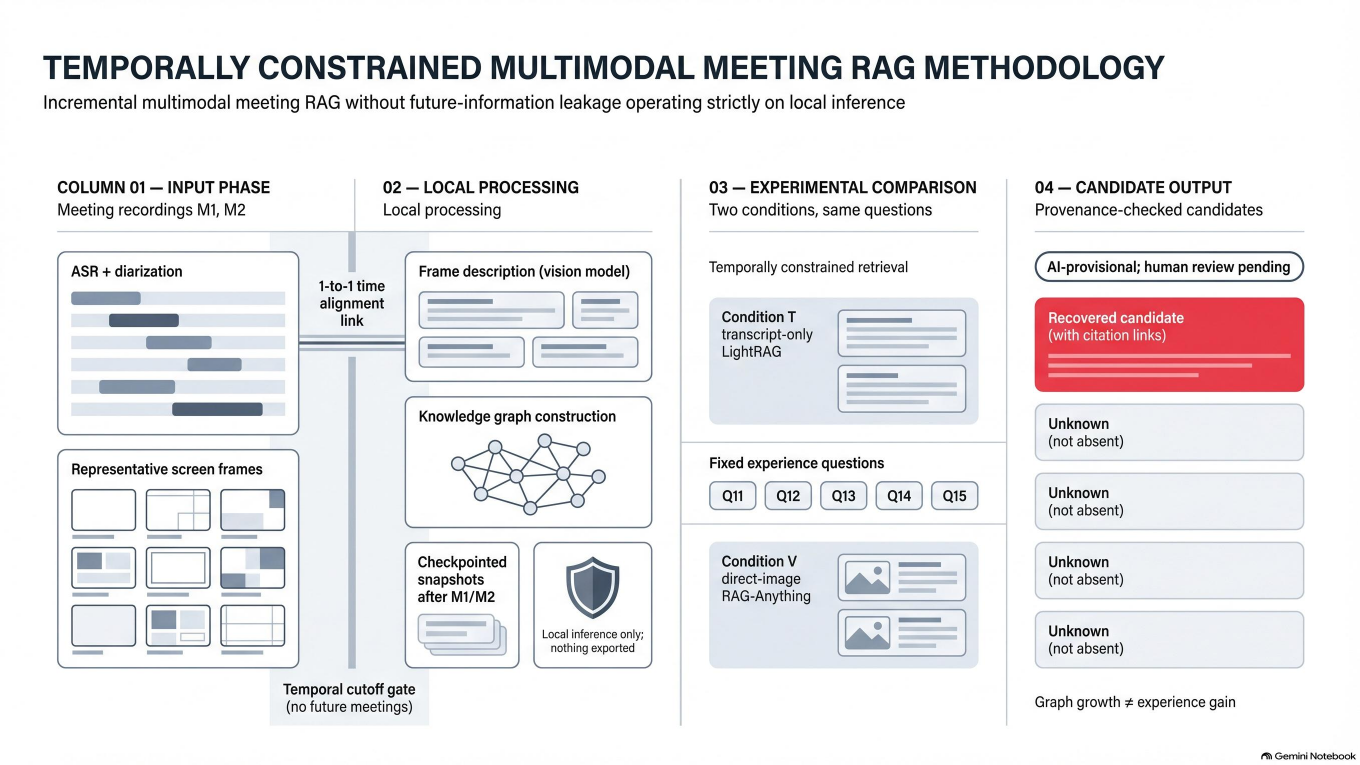}
\caption{Four stages of temporally constrained multimodal meeting RAG.
(1)~\emph{Input:} prepare timestamped, speaker-labeled utterances and link
eligible utterances to representative screen frames; a frame can be reused
across utterances.
(2)~\emph{Local processing:} describe frames for image-informed indexing and
build checkpointed graph snapshots using only evidence available by each
meeting cutoff.
(3)~\emph{Experimental comparison:} query the transcript-only (T) and
image-informed (V) snapshots with the same five competency questions
(Q11--Q15).
(4)~\emph{Candidate output:} synthesize AI-provisional experience candidates
from saved retrievals and check their source links. The image-informed
final snapshot yielded one evidence-linked candidate and four
\emph{unknown} outputs. Unknown does not establish absence, and neither
source links nor graph growth establish human-validated experience gain.}
\label{fig:method-overview}
\end{figure*}

Figure~\ref{fig:method-overview} summarizes the four stages of the methodology.

\subsection{Local evidence boundary}
Recordings, derived utterances, frames, prompts, responses, graphs, and
review files remain local. The model adapter accepts only local HTTP
addresses and records the installed model digests and server version.
An external hosted judge is not part of this protocol. Local processing
does not itself establish access control, anonymization, or permission to
publish; these remain separate requirements.

\subsection{Utterance--frame conversion}
\label{sec:conversion}
The converter reads normalized ASR segments and the predecessor's
frame-candidate manifest without modifying them. Utterances are ordered by
start time and assigned meeting-qualified IDs. The predecessor sampled
frame candidates only for utterances lasting at least $0.2$ seconds.
The converter follows that eligibility rule to interpret candidate segment
indices but retains all utterances, including shorter ones, as text.

For an eligible utterance, the converter checks that the candidate's
recorded interval matches the utterance interval within $10^{-6}$ seconds
and that its candidate timestamp lies within that interval. Each candidate
must resolve to an existing representative marked as retained. A
representative image is inserted once per prepared meeting, while
every candidate-to-utterance link is retained in the provenance sidecar.
The representative's timestamp is recorded separately: a reused
representative need not occur within every linked utterance's interval.

The resulting content list alternates identified text with newly encountered
images. Text headers preserve meeting ID, utterance ID, interval, speaker,
and representative-frame references. Image captions preserve meeting ID,
frame ID, representative timestamp, and first linked utterance.
The sidecar supports auditing, but its existence does not prove that the
retrieval library has encoded every temporal or semantic association.
Missing images, inconsistent intervals, and unresolved representatives are
errors rather than silently omitted data.

\subsection{Comparison conditions}
\label{sec:conditions}
Both conditions use the same normalized ASR utterances, chronology, five
questions, text-generation model (Qwen3 32B), and embedding model
(BGE-M3); implementation settings are given in Section~\ref{sec:impl}. Condition T removes
image-derived frame-reference fields and excludes images. It does not use
the predecessor's fused transcript, which may contain vision-derived
annotations; thus it is an ASR-only comparator, not an exact rerun of every
predecessor component.

Condition V passes actual image items to RAG-Anything's direct insertion
interface. A local vision-language model, Inkling 2 Mini Q3 (hereafter
Inkling), interprets the images during ingestion.
Both conditions subsequently query their LightRAG indices with a text
generator. The current evaluation path does not send retrieved raw images
to the final answer generator. Consequently, this is a comparison of
ASR-only indexing with image-informed indexing and text-mediated answering,
not a test of native visual reasoning at answer time.

For the initial image-ingestion attempt, the predecessor's \texttt{light2}
prompt is reused verbatim. It directs Inkling to ignore application menus, window borders,
meeting avatars, and notifications, and attend only to the displayed
document, drawing, photograph, or data. It requests a one- or two-sentence
English summary and three to five salient Japanese technical terms,
allowing an empty term list when none are visible. It does not request
exhaustive OCR or send surrounding utterances to the vision model.
A constrained JSON response is validated against length and shape limits
and adapted to RAG-Anything's image-description schema: the summary and
terms form the description, with an image-entity identifier derived from
the original source-prompt hash. The original image pixels are retained.
These term candidates are indexing aids, not reference evidence labels.

Dependency incompatibility requires different LightRAG versions
(Section~\ref{sec:setup}). Condition differences therefore include software
version and ingestion-wrapper behavior. An observed difference cannot be
attributed causally to images alone.

\subsection{Incremental construction and recovery}
\label{sec:incremental}
Input is processed in batches containing at most 20 utterances and their
following image items. Before a batch, the owned graph storage is copied
to a rollback directory, and the active batch is recorded. A successful
batch must have a processed document status and no captured adapter or
library errors. For condition V, image descriptions are generated and
validated before graph insertion. The count of validated callback
responses must equal the number of images actually submitted to the
wrapper; unresolved images are excluded and explicitly recorded, not
represented by placeholder descriptions.

A durable per-image queue caches successful JSON descriptions and records
image hashes, source batches, methods, seeds, outcomes, and elapsed times.
If an image fails its bounded recovery, it is retried with different seeds
before the batch merge. Persistent failures do not prevent the utterances
and successful images from being indexed. At the meeting boundary, queued
images are retried again, before freezing the stage snapshot. Model
generation is not repeated for cached successful images, including after
an interrupted batch. Non-image ingestion and storage errors remain fatal.
Manifests and comparison reports list unresolved image counts, sources,
and causes; a build with unresolved images is an explicitly incomplete
image-indexing condition.

Completed batch IDs are persisted. If a batch fails, the next compatible
run restores the pre-batch storage and retains the interrupted storage
separately. After each meeting, the complete graph storage is copied to a
stage-specific snapshot, and exact node and edge IDs are exported.
Later ingestion does not overwrite the earlier stage snapshot.

Run manifests record input and image hashes, model digests, code hashes,
library and Python versions, host, and batching settings. Ordinary resume
rejects a mismatch. A narrowly constrained, explicit upgrade can preserve
completed evidence-screening or ingestion batches across the corresponding
known retry-policy change; the previous specification is retained in its
history. Ingestion upgrades also record the completed-batch count and
interrupted batch, reject runs with evaluation queries, and retain frozen
stage snapshots. The comparison report preserves this history rather than
representing retained batches as reprocessed under the new policy. This exception is
not permission to change the corpus, questions, or models mid-run.
Changing the initial image-description prompt instead requires a separate complete
condition-V build; the current protocol retains the completed condition-T
snapshots and rebuilds all images under \texttt{light2}, without mixing
the earlier image batches into the experimental build.
A subsequent context-only increase may retain successful, untruncated
\texttt{light2} batches through a separate known-code migration. The
previous context budget and completed-batch boundary remain in the
manifest and comparison report; retained batches are not represented as
having run under the increased context budget.
A further known-code migration permits a compact recovery prompt only on
image output-length retries, while retaining completed batches. Its
prompt hash and the migration boundary are recorded; retained batches
are not represented as processed under the revised retry policy.

\subsection{Bounded context and explicit failure}
\label{sec:context}
Except for ingestion-time \texttt{light2} image descriptions, the shared
chat adapter requests a 16,384-token context and initially at
most 4,096 generated tokens at temperature zero. If generation reaches
that output limit, the incomplete response is discarded and the same
input is retried once with an output allowance of
$\min(8{,}192,\,16{,}384-n_{\mathrm{prompt}})$ tokens, only if this
increases the allowance. It records server-reported prompt and completion
token counts, termination reason, elapsed time, attempt number, and
requested output allowance. Missing token counts, empty responses,
other non-stop termination, and persistent output truncation are errors.
Prompts reporting more than 12,288 tokens are rejected to preserve the
initial response allowance; each retry must also fit within the context.
Embedding requests disable truncation.

The \texttt{light2} image-description path uses a 16,384-token context at
temperature 0.1, with an initial 4,096-token output allowance. An
output-length retry is bounded by
$\min(8{,}192,\,16{,}384-n_{\mathrm{prompt}})$ and occurs at most once,
only when this increases the allowance. This permits the full 8,192-token
output cap when the input uses at most 8,192 tokens, without increasing
that output cap. Inkling's thinking configuration is left unchanged.
Only on this image-description retry, a compact English restatement of
the summary-and-Japanese-term task replaces the initial prompt. It
explicitly prohibits enumerating identifiers, table rows, cells, or
numeric sequences, and omits uncertain details rather than guessing.
The image, temperature, JSON constraint, and validation rules remain
unchanged. This retry alone requests a repetition penalty of 1.2;
the initial attempt retains its previous sampling configuration.
The approved known-code migration preserves completed batches and the
earlier stage snapshot, recording the previous policy and batch boundary.
Retained images are not described as processed with this penalty.
The subsequent queue-policy migration retains completed batches and
frozen snapshots. A final queue retry creates a separate recovery version:
newly recovered images are appended only to copies of the relevant stage
storages. M1 images may augment both stage copies, whereas M2 images
augment only the M2 copy. The original snapshots and prior queries are
not overwritten; evaluation of the recovery version requires new queries
and ratings.
The retry allowance uses the initial prompt count, and the
reported retry prompt count plus requested allowance is checked again
against the context budget. Attempt records include prompt hashes,
whether the recovery prompt was used, and content and thinking character
counts and the requested repetition penalty, but not the thinking text
itself. A vision-count failure
reports the captured underlying adapter and library errors.
Summaries are limited
to 800 characters and term lists to five entries of at most 80 characters
each. Invalid responses remain failures, not placeholder descriptions; persistent
image failures are recorded in the queue rather than aborting all ingestion.
This ingestion-only policy does not alter evidence screening or AI judging.

Only image recovery retries use streaming and conservative thinking-loop
guards: more than 24,000 thinking characters, a sequence of at least 128
increasing alphabetic-prefixed identifiers, or at least six repetitions of
a sentence of 80 or more characters within the trailing 12,000 characters.
The character limit exceeds roughly twice the observed 12,223-character
successful trace; these are diagnostic heuristics, not guaranteed
loop detection or a zero-false-positive criterion. An aborted stream is
never accepted as a completed description. Seed progression is persisted
so a restarted queue does not repeat the same failed seed.

As a last resort for unresolved images, a separate recovery method asks
Inkling for at most eight short observations, each of at most 160 characters,
limited to visible words and diagram elements without row enumeration.
Qwen3 then produces the summary and terms from those observations alone.
Terms absent from the visual observations are rejected. This two-stage
method is marked separately from ordinary light2 and its seeded retries;
it does not change Inkling's thinking configuration or exceed the
4,096-to-8,192 output allowance.

A targeted extra-token probe checks suspicious prompt counts near the
observed half-window truncation region. This is a diagnostic heuristic,
not a proof that every server-side truncation mode is detected.
Temperature zero likewise does not guarantee bitwise reproducibility.
Successful completion of an inference call is not a correctness judgment.

\subsection{Embedding payload bounds and recoverable vector failures}
\label{sec:embedding-recovery}
Accumulated entity descriptions can exceed an embedding endpoint's input
limit even when their graph metadata remains valid. The prototype therefore
separates the text submitted for vectorization from the full description
stored in the graph and vector-store metadata. Each embedding request
contains one text and at most 32,768 serialized UTF-8 bytes. The text is
bounded to 4,096 UTF-8 bytes by retaining its head and tail around an
explicit omission marker; this is a byte bound rather than a tokenizer-level
guarantee. On HTTP 413, the original text is retried at progressively
smaller limits of 2,048, 1,024, 512, and 256 bytes. Other errors and
invalid embedding dimensions remain fatal.

If every bounded attempt receives HTTP 413, the affected vector upsert is
skipped without substituting a zero vector; processing continues, and the
target, lengths, attempts, and outcome are written to an audit log and
summary. Existing vectors can consequently remain stale, so skipped
updates mark retrieval as potentially incomplete. Successful truncation
is also audited. This policy applies to entity and relation embeddings
without changing graph descriptions, generated summaries, or evaluation
questions.

\subsection{Reference evidence before answer inspection}
\label{sec:gold}
The questions are fixed before evaluating the full-project outputs.
A local Inkling screening pass examines all prepared utterances and
representative images. Work items contain up to 20 utterances and at most
two attached images by default; image-rich groups repeat their text across
image subsets. Text-only work items still use Inkling. Its allowed frame
IDs refer only to images attached to that work item, not every frame
reference mentioned by an utterance.

For each question, Inkling proposes \emph{candidate}, \emph{none}, or
\emph{uncertain}, with a reason and in-scope source IDs. The response must
cover the requested questions and pass structural and source-ID
validation. An output-length failure or invalid batch response triggers
question-wise screening. Question-wise incomplete or invalid responses
receive at most three attempts with validation feedback; persistent
failure stops processing. Failed responses are not accepted as candidates.
Successful work items are saved for resume, and their extraction method
is recorded. Retry-policy changes are part of provenance, not empirical
lessons asserted in this paper.

\paragraph{Human-confirmation path.}
A human can inspect original utterances and images before seeing the
evaluated answers. Each stage--question entry is assigned
\emph{present}, \emph{absent}, or \emph{unknown}. Present requires
identified evidence; absent requires a justified review of absence;
unreviewed or ambiguous content must not be relabeled absent simply
because Inkling proposed no candidate. Unknown carries no positive evidence
and is distinct from a review that has not yet been completed.

References may identify utterances, frames, or both. A combined reference
must link a frame to that utterance in the prepared metadata. Image
references require explicit human visual confirmation. Stage 1 references
may cite only $M_1$. The system requires a reviewer identifier and completed
review flags for all ten entries before human-confirmed evaluation can run.
Question and reference-file hashes bind downstream outputs to that version.
The review UI prevents reference editing once query output directories
exist; this is a workflow guard, not an immutable archival system.

\paragraph{Provisional AI-only reference.}
To limit the immediate review burden, the current case study instead
freezes a separate, explicitly typed AI reference. The provisional
positive set is the deduplicated union of source IDs in validated
Inkling observations labeled candidate. Uncertain observations and
questions without positive candidates remain unknown, not absent.
Utterance and frame IDs are recorded separately: co-occurrence in a batch
does not establish a pair. Time cutoffs, source IDs, and input hashes are
still checked.

No manually saved trial entry is an input to this path. Human review
and visual-confirmation flags remain false; an explicit provisional-mode
option is required for downstream execution. The reference is frozen
before answer generation. It is an unverified AI reference, not a gold
set or a substitute for expert validation. Constructing an
expert-reviewed gold set to improve operational validity is deferred to
Section~\ref{sec:expert-gold}.

\subsection{Querying frozen stages}
The five questions are issued separately to each condition and stage,
yielding 20 planned answers. Hybrid retrieval is configured without
reranking, with entity, relation, and total retrieval-context budgets of
2,000, 2,500, and 9,000 tokens, respectively. These are library retrieval
budgets, not the full prompt size. The prompt asks for meeting IDs and
times, a distinction between recorded facts and inference, and an
explicit \emph{unknown} when evidence is insufficient.

Answers and returned chunks are saved from the same API result, rather
than retrieving once and generating again for display. Query execution
checks the frozen questions, typed references, source identities,
model identities, stage availability, and condition-specific library
version. Existing query output directories are not overwritten.

\subsection{AI answer assessment and optional human review}
\label{sec:review}
In the human-confirmation path, a separate local Inkling pass receives the
question, answer, returned references and chunks, human reference evidence,
and referenced original images. It proposes four independent judgments:
citation existence, source accuracy, perspective fit, and abstention
appropriateness. AI suggestions remain separate from the human rating
fields; they do not automatically become reviewed judgments.

In that path, the default judge attaches at most two reference images and stops if the
limit would omit an image. Returned chunk text is bounded to 12,000
characters for this pass. If this truncates the judge's retrieval context,
all AI suggestions for that answer are marked unclear. This character
budget is distinct from the inference context limit.

In the selected AI-only path, the judge uses original utterances and
images identifiable in the returned chunks and admissible at the
evaluated stage, independently of whether those IDs occur in the
positive AI reference. The default limits are two original images,
2,500 characters of original utterances, and 6,000 characters of
retrieved chunk text. If original-source context is incomplete,
unidentifiable, or the AI reference label is unknown, source accuracy
and abstention appropriateness are forced to unclear. If retrieved
chunk text is truncated, all four ratings are forced to unclear.
The output records these limitations; omitted evidence is not
silently treated as verified. AI ratings remain separate from unused
human rating fields.

For future human confirmation, the browser UI presents one question at a time: two columns compare
reference evidence across stages, while the answer-review mode shows a
two-stage by two-condition arrangement. Original evidence and retrieved
chunks can be expanded. Human judgments use yes, no, unclear, not
applicable, or unreviewed; the last category remains an explicit missing
assessment. Saving preserves hashes binding review to the answers.
The UI is local-only, token-protected, and detects intervening file
changes. No claim of blind review or inter-rater agreement is made:
condition labels and AI suggestions are visible.

\subsection{Bounded split-evidence judging}
\label{sec:split-review}
The first full-project judging configuration bounded retrieved text and
attached images per call. If its input was truncated, the system correctly
withheld all four AI ratings, but this produced predominantly unclear
judgments. The completed PJ01 review therefore used a separate, versioned
split-evidence protocol. It retains the full answer and question as
context, segments substantive answer claims into review units, and
constructs bounded views over retrieved chunks and identifiable,
temporally admissible original utterances or frames. Each view is limited
to eight target claims, 2,000-byte text pieces, one image, and a
10,000-byte prompt; chunk-only views cannot make source-support findings.
Original-source findings must use the exact citation-linked records
permitted for each claim.

The assessor must acknowledge every supplied record. A claim is supported
only when the whole claim is directly supported by original evidence;
contradiction requires explicit conflicting evidence, and missing evidence
alone is not evidence of absence. Invalid or incomplete views are not
silently accepted: the failed view is retried under bounded subdivision
and validation, and aggregate results are emitted only after all planned
views validate. A separate overview checks perspective fit and whether
claims fall outside the reviewed answer units. These checks improve
coverage and traceability, not assessor independence or factual validity.
AI suggestions remain provisional and do not populate human-rating fields.

\subsection{Separate Q11--Q15 experience synthesis}
\label{sec:cq-synthesis}
After a frozen stage and all five saved retrieval results are complete, a
separate local generation pass can synthesize one experience candidate
per fixed question (Q11--Q15; Section~\ref{sec:perspectives}). It receives only the saved query's ordered knowledge
relations and chunk excerpts, not a new retrieval or the original answer
assessment. Excerpts are prefix-bounded to 3,600 bytes; serialized chunks
and relations are separately budgeted at 5,500 and 2,000 bytes, and the
complete prompt is capped at 10,000 UTF-8 bytes. Every omission or
truncation is recorded. The output separates observations from an
AI-interpreted lesson, applicability, and limits. A candidate requires
an exact, contiguous quotation of at most 240 characters from a supplied
chunk and may cite only displayed relation IDs. If the context does not
support a reusable experience, the output must be \emph{unknown}, with
no invented experience or lesson.

The five outputs are stored separately from answers, provisional
references, and ratings. Provenance checks bind them to the question
hashes, saved retrievals, frozen graph, condition, and stage. The exported
record explicitly remains AI-provisional and human-unreviewed. An
attached visualization can show those source associations, but quotations
and graph relations neither verify the lesson nor record model reasoning.

\begin{algorithm}[t]
\caption{Staged project experience evaluation}
\label{alg:workflow}
\begin{algorithmic}[1]
\Require Meetings $M_1,M_2$; fixed questions $Q$
\State Validate and convert utterances and frames
\For{$c\in\{\mathrm{T},\mathrm{V}\}$}
  \For{$t=1,2$}
    \State Ingest validated batches with rollback
    \State Save stage index $G_t^c$ and graph IDs
  \EndFor
\EndFor
\State Screen evidence locally; validate source IDs
\State Freeze AI references or separately human-reviewed references
\State Record reference type and freeze question and reference hashes
\ForAll{$(c,t,q)\in\{\mathrm{T},\mathrm{V}\}\times\{1,2\}\times Q$}
  \State Save $(R_{tq}^c,A_{tq}^c)$ from one query
  \State Record provisional AI judgments separately from human ratings
  \If{human-confirmation path}
    \State Human inspects evidence and records judgments
  \EndIf
\EndFor
\State Report graph changes, retrieval counts, and assessor-specific ratings
\end{algorithmic}
\end{algorithm}
Algorithm~\ref{alg:workflow} allows graph construction and evidence
screening in either order, but both precede evaluation. The reference
must be frozen before answer generation; human-confirmed references
must also be established before reviewers see evaluated answers.

\section{Experimental Design}
\label{sec:setup}
\subsection{Case-study scope}
The initial case is one repair-design project, PJ01, with two meetings in
chronological order. Prepared input sizes are shown in
Table~\ref{tab:data}; these are corpus inventory counts, not evaluation
results. The normalized ASR assets are reused rather than regenerated
or scored as a new speech-recognition experiment.

\begin{table}[t]
\centering
\setlength{\belowcaptionskip}{.5\baselineskip}
\caption{Prepared input inventory. Image counts are meeting-wise
representatives, not independently verified evidence instances.}
\label{tab:data}
\begin{tabular}{lrr}
\toprule
Meeting & Utterances & Images \\
\midrule
$M_1$ & 1,230 & 261 \\
$M_2$ & 4,626 & 228 \\
\midrule
Total & 5,856 & 489 \\
\bottomrule
\end{tabular}
\vspace{-6pt}
\end{table}

Agreement between hashes of the available video copies does not establish
which exact source produced the reused ASR assets. Their generation
lineage and visual correspondence remain separate validity checks.
The intended case study is descriptive; two stages and five questions
do not constitute ten independent projects.

\subsection{Project experience perspectives}
\label{sec:perspectives}
The predecessor's Q1--Q10 tested basic factual and multi-hop retrieval,
such as finding decisions and their supporting evidence. This pilot
instead evaluates Q11--Q15, the core \emph{competency questions} (CQs)
for organizational experience. They specify what a project knowledge
representation should be able to answer about recorded experience and
its potential reuse. The English summaries below follow the authoritative
Japanese prompts:
\begin{enumerate}[label=Q1\arabic*:, leftmargin=*]
  \item Past successes or failures and lessons concerning design standards.
  \item Current field-survey experience, observed deterioration, and causes.
  \item Quality-defining problem definitions, responses, and design judgments.
  \item Rationale or improvements in standard, inheritable work processes.
  \item Damage-to-cause reasoning and symptomatic versus cause-directed repair.
\end{enumerate}
These summaries leave the frozen Japanese prompts and reference hash
unchanged. The five CQs do not exhaust engineering knowledge.

\subsection{Implementation settings}
\label{sec:impl}
Condition T uses LightRAG 1.5.8. Condition V uses RAG-Anything 1.4.4
with LightRAG 1.4.16 in a separate environment. Qwen3 32B generates text;
Inkling 2 Mini Q3 handles image ingestion, evidence screening, and AI review;
BGE-M3 supplies 1,024-dimensional embeddings. Installed model digests
disambiguate local model tags. Text-LLM and embedding concurrency are each
limited to one during indexing and querying; image-description scheduling
follows the RAG-Anything wrapper rather than the text-LLM semaphore.
The local adapter requests GPU offloading; actual placement must be
verified at runtime.

The target environment is a Windows workstation with an RTX 5090.
GPU visibility and server configuration are recorded operational conditions,
not experimental outcomes here. Long-running stages are launched from the
operator's terminal.

\subsection{Graph change}
Let $V_t^c$ and $L_t^c$ denote exported node and canonicalized endpoint-pair
sets. Additions and removals are recorded separately:
\begin{equation}
\begin{split}
 N_{\mathrm{add}}^c&=|V_2^c\setminus V_1^c|,\quad
 N_{\mathrm{remove}}^c=|V_1^c\setminus V_2^c|,\\
 L_{\mathrm{add}}^c&=|L_2^c\setminus L_1^c|,\quad
 L_{\mathrm{remove}}^c=|L_1^c\setminus L_2^c|.
\end{split}
\label{eq:growth}
\end{equation}
These exact-ID statistics omit changes to descriptions, weights, or the
truth of relations. They describe representation change, not the amount
of validated organizational experience.
Equation~\ref{eq:growth} therefore supports a structural inventory only.

\subsection{Proposed experience increment}
\label{sec:experience-increment}
To complement graph change, we propose an experience-level measure.
An experience unit is a distinct, context-qualified proposition addressing
one or more of the five perspectives, such as a field observation and its
stated implication or a recorded rationale for a design decision.
It is not a node, a source-ID count, or an unverified generated claim.
Let $K_t^c$ be the set of such units recovered in the five answers at
stage $t$, each confirmed by a human as perspective-relevant and
supported by temporally admissible original evidence with resolvable
citations. Proposition identity is reconciled across stages and
conditions; paraphrases and repeated mentions count once, with
perspective tags retained for stratified reporting.

The proposed increment is reported as gains and losses, rather than a
single assumed-monotone curve:
\begin{equation}
\begin{aligned}
 K_{\mathrm{gain}}^c&=K_2^c\setminus K_1^c,\qquad
 K_{\mathrm{loss}}^c=K_1^c\setminus K_2^c,\\
 \Delta K^c&=|K_{\mathrm{gain}}^c|-|K_{\mathrm{loss}}^c|.
\end{aligned}
\label{eq:experience-increment}
\end{equation}
Equation~\ref{eq:experience-increment} measures a change in validated,
retrievable experience under the fixed probes, not all experience
possessed by a team. Gains may include earlier experience missed at
stage 1, not only experience newly recorded in $M_2$; these cases should
be distinguished by checking original evidence available at $\tau_1$.
Losses indicate previously recovered units absent from later answers,
not necessarily deletion from the graph.

This is a proposed manual semantic-coding layer for the experiment.
The existing summarizer computes graph differences, identifier recall,
and answer-level rating counts; it does not yet deduplicate propositions
or calculate $K_t^c$. Before coding results, an explicit unit-matching
rubric and evidence ledger must be fixed, preserving stage cutoffs.
The planned evaluation compares these experience gains and losses with
the graph increments of Equation~\ref{eq:growth} for each condition,
without equating structural expansion with useful knowledge.
The AI-only pilot does not measure this human-validated increment.

\subsection{Identifier-based retrieval recall}
For source type $s\in\{\text{utterance},\text{frame}\}$, let $E_{tq}^s$
be the unique meeting-qualified IDs in present-labeled reference entries.
Let $h_s(e,R_{tq}^c[1:k])$ indicate that ID $e$ is found in the first
$k$ returned chunks using the implementation's matching rule. Report
\begin{equation}
\begin{aligned}
 \operatorname{Recall}_{t,s}^c@k =
 \frac{\sum_{q\in Q}\sum_{e\in E_{tq}^s}
 h_s(e,R_{tq}^c[1:k])}
 {\sum_{q\in Q}|E_{tq}^s|},\\
 k\in\{5,10\}.
\end{aligned}
 \label{eq:recall}
\end{equation}
Zero denominators are reported as undefined, not as zero.
This is micro-aggregation across question--source pairs: an ID shared
by different questions contributes once to each question's denominator.
Unknown and absent reference entries do not contribute positive IDs.
For the provisional AI-only path, the same ID-counting mechanism uses
the positive AI reference $\widetilde{E}_{tq}$ and is reported as
\emph{AI-reference ID coverage}, not recall against expert gold or
an estimate of semantically correct retrieval.

Utterance matching requires the segment ID and meeting association.
Frame matching additionally requires an image-path line in an image
chunk whose filename stem matches the frame ID. A frame reference
mentioned in transcript text alone is not image retrieval.
The cutoff uses returned chunk order, not an independently calibrated
ranking score. Human reference selection may be incomplete, so
Equation~\ref{eq:recall} is recall against the reviewed reference set,
not verified recall over all relevant material. Identifier presence also
does not establish that the generated answer uses that evidence correctly.

\subsection{Answer-review reporting}
For each of the four review dimensions, report category counts separately
for condition, stage, and assessor type. The current pilot aggregates
AI ratings only; no manual trial rating is used. Citation existence asks whether an answer's
citation resolves to a supplied reference. Source accuracy asks whether
the cited source supports the asserted content. Perspective fit asks
whether the answer addresses the probe. Abstention appropriateness asks
whether the expressed uncertainty or decision not to answer is justified;
not applicable is retained where neither abstention nor its necessity
is at issue.

The summarizer stores AI counts separately and leaves all human fields
unreviewed in the AI-only path. In the human-confirmation path, it
preserves all five human categories, including unreviewed.
It does not collapse them into one correctness score or silently treat
missing reviews as failures. Any subsequent rate must state its numerator
and the treatment of unclear, not applicable, and unreviewed cases.
Stage-to-stage differences are descriptive, since admissible evidence and
reference sets also change when the second meeting is added.

\section{Results}
\label{sec:results}
\subsection{Prototype completion and graph-level observations}
The planned PJ01 run completed for both conditions, both chronological
stages, and all five fixed questions. The results are descriptive
observations from a single project. Table~\ref{tab:pj01-prototype} reports
the graph inventories and identifier-based coverage against the provisional
AI reference at $k=5$ and $k=10$. These are counts of matching IDs, not
validated semantic recall.

\begin{table*}[t]
\centering
\caption{PJ01 prototype inventories and AI-reference identifier coverage.
Graph counts are nodes/edges at each frozen stage. Coverage is the share
of reference IDs found in the first $k$ chunks. Utterance IDs identify
speech segments, not conversations. The AI reference is not
expert-validated.}
\label{tab:pj01-prototype}
\begin{tabular}{llrrrrr}
\toprule
 & & & \multicolumn{2}{c}{Utterance IDs} & \multicolumn{2}{c}{Frame IDs} \\
\cmidrule(lr){4-5}\cmidrule(lr){6-7}
Condition & Snapshot & Graph nodes/edges & $k=5$ & $k=10$ & $k=5$ & $k=10$ \\
\midrule
Text-only & After $M_1$ & 584 / 640 & 13 / 189 & 13 / 189 & 0 / 125 & 0 / 125 \\
Text-only & After $M_2$ & 2,020 / 2,643 & 12 / 272 & 12 / 272 & 0 / 138 & 0 / 138 \\
Image-informed & After $M_1$ & 1,476 / 4,064 & 13 / 189 & 18 / 189 & 5 / 125 & 8 / 125 \\
Image-informed & After $M_2$ & 3,036 / 7,686 & 11 / 272 & 13 / 272 & 2 / 138 & 3 / 138 \\
\bottomrule
\end{tabular}
\end{table*}

Between the two snapshots, exact-ID comparison found 1,436 added nodes
and 2,003 added edges in the text-only graph, and 1,560 added nodes and
3,622 added edges in the image-informed graph; no removals were reported.
Text-only coverage was identical at $k=5$ and $k=10$, whereas the
image-informed condition gained a few matches at $k=10$.
At the final snapshot, the larger image-informed graph matched 11/272
utterance IDs at $k=5$ and 13/272 at $k=10$, compared with 12/272 at both
cutoffs for the text-only graph, and matched only 2/138 and 3/138 frame
IDs, respectively. These small differences do not indicate a consistent
advantage. Different LightRAG versions and ingestion paths prevent
attribution of these descriptive differences to images alone.

\subsection{Split-evidence AI review}
All 20 planned answers (five questions, two stages, and two conditions)
completed under the bounded split-evidence protocol, with all planned
views validated. Eight answers required automatic subdivision of failed
views. Table~\ref{tab:pj01-review} aggregates the four AI-provisional
dimensions. Across 80 ratings, 40 were \emph{yes}, 12 \emph{no}, and 28
\emph{unclear}. A preceding truncated-input protocol had yielded 78
\emph{unclear} ratings out of 80; the reduction reflects broader review
coverage and must not be interpreted as improved answer quality.

\begin{table}[t]
\centering
\caption{AI-provisional answer-review counts over 20 answers. No human
ratings were entered.}
\label{tab:pj01-review}
\begin{tabular}{lrrr}
\toprule
Dimension & Yes & No & Unclear \\
\midrule
Citation-ID mapping & 20 & 0 & 0 \\
Source accuracy & 0 & 6 & 14 \\
Perspective fit & 20 & 0 & 0 \\
Abstention appropriateness & 0 & 6 & 14 \\
\bottomrule
\end{tabular}
\end{table}

All 20 answers were judged to map cited identifiers to supplied references
and to address their assigned perspective. In contrast, source accuracy
received no \emph{yes} ratings, and 14 of 20 source-accuracy judgments
remained unclear. Identifier resolution therefore did not establish that
a citation supported its claim. Human rating fields remained unreviewed;
these results provide neither an expert-validated gold comparison nor an
independent estimate of answer quality.

\subsection{Separate experience-synthesis prototype}
For the image-informed $M_2$ snapshot, a second-stage synthesis was run
over the five saved Q11--Q15 retrieval results. It produced one
\emph{candidate} for Q12 and \emph{unknown} for Q11 and Q13--Q15. Every
question's supplied context was marked truncated or partially omitted,
so the four unknown outputs cannot be interpreted as evidence that the
meeting lacked the corresponding experience. The Q12 candidate cited two
image chunks from $M_1$ and three retrieved relations. Its cited excerpts
describe bridge-site images; the two excerpts refer to views of the same
displayed document and are not independent observations. The candidate
is therefore an inspectable AI interpretation, not a human-confirmed
engineering lesson.

\begin{figure*}[t]
\centering
\includegraphics[width=\textwidth]{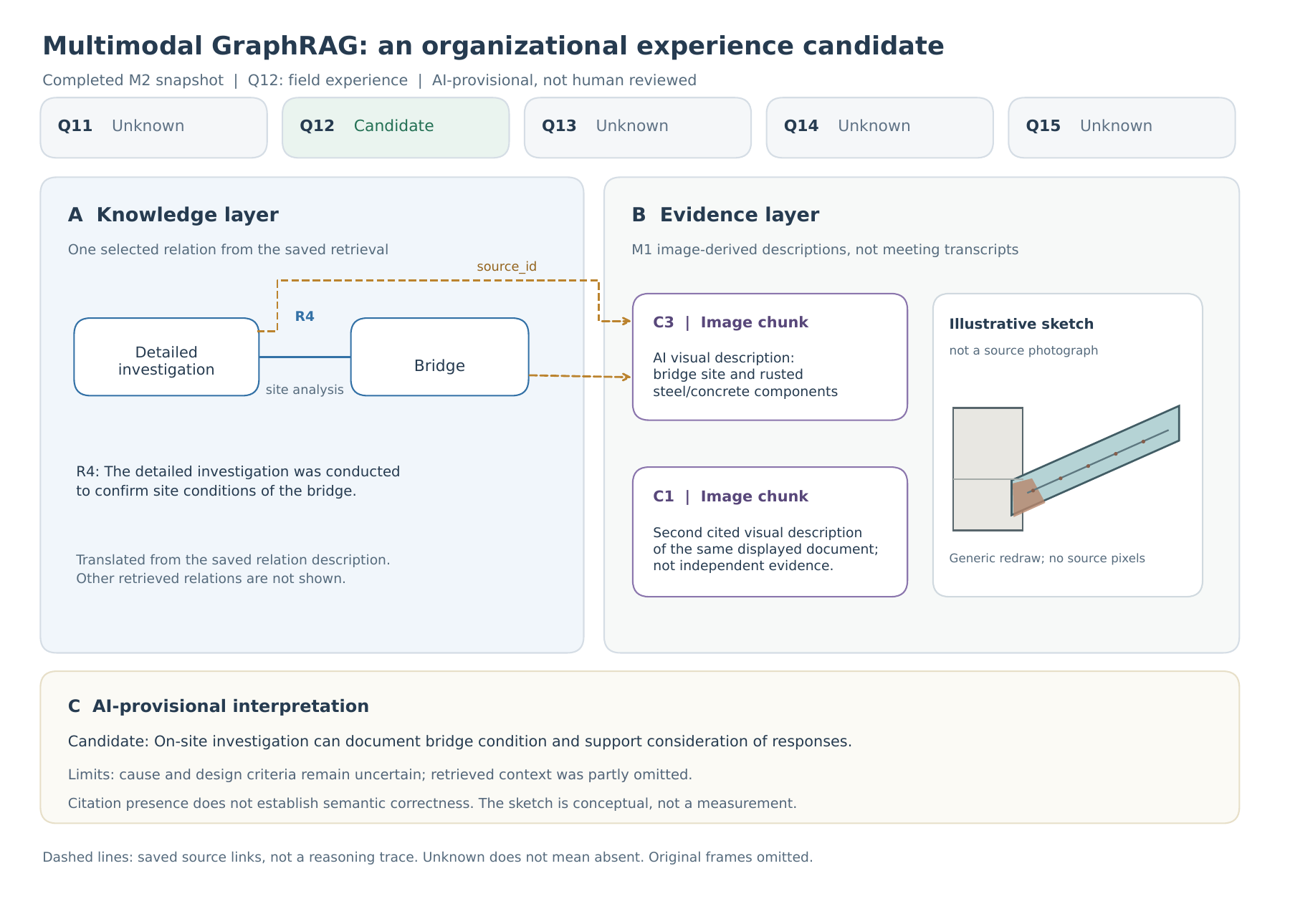}
\caption{English, redacted visualization of the Q12 experience candidate
from the image-informed $M_2$ snapshot. The conceptual sketch replaces
original meeting frames; source links are shown for provenance, not as a
recorded reasoning trace. The candidate and its source interpretation
remain AI-provisional and require human review.}
\label{fig:pj01-cq-q12}
\end{figure*}

Figure~\ref{fig:pj01-cq-q12} illustrates how the prototype places a
selected knowledge relation, its source-associated image chunks, and a
separate provisional experience interpretation side by side. The original
frames and meeting-specific identifiers are omitted. The figure is a
traceability example, not a qualitative validation of the candidate.

\subsection{Embedding recovery outcome}
During the image-informed $M_2$ run, the embedding policy truncated 277
inputs to the configured UTF-8 byte budget. The final report recorded zero
HTTP 413 attempts, zero skipped vector updates, and
\texttt{retrieval\_incomplete=false}. Graph descriptions and vector-store
metadata were retained independently of the bounded embedding text.
This confirms successful operation of the recovery policy for this run;
it does not establish semantic equivalence between full and truncated
embeddings.

\section{Empirical Lessons}
\label{sec:lessons}
The completed prototype yields several methodological lessons, each
limited to this case:
\begin{enumerate}[leftmargin=*]
  \item \textbf{Keep structural scale separate from evidence coverage.}
  The image-informed graph grew to 3,036 nodes and 7,686 edges, yet its
  final utterance-ID coverage was 11/272 at $k=5$ (13/272 at $k=10$) and
  frame-ID coverage was 2/138 (3/138). Graph size is not a quality
  surrogate.
  \item \textbf{Identifier checks are a necessary but insufficient
  citation test.} All 20 answers mapped citations to supplied IDs, while
  source accuracy received zero \emph{yes} ratings. Evaluation must test
  source support separately from identifier resolution.
  \item \textbf{Review completeness needs an explicit protocol.} Bounded
  splitting reduced unclear ratings relative to the earlier truncated
  pass, but left 14/20 source judgments unclear and did not add human
  evidence. Coverage recovery should not be presented as an accuracy gain.
  \item \textbf{Unknown is an important synthesis outcome.} Four of five
  Q11--Q15 summaries were unknown under partially omitted contexts.
  Reporting omissions and preserving unknown avoids converting retrieval
  failure into a claim of project-wide absence.
  \item \textbf{Bounded payloads require an audit trail.} The embedding
  cap handled 277 truncated inputs with no skipped update in the final
  image-informed run. The same run still requires downstream quality
  checks because successful vectorization is not semantic validation.
\end{enumerate}
These lessons do not establish superior multimodal retrieval, valid
experience claims, or improved organizational learning.

\section{Design Limitations and Scope}
\label{sec:limitations}
The initial design cannot isolate the effect of image availability from
library-version and ingestion differences. It includes neither repeated
seeds nor a version-matched ablation, and makes no statistical superiority
claim. A small single-project corpus cannot establish cross-project
generalization or the safety of engineering recommendations.

Inkling participates in indexing, evidence screening, and answer judging.
Shared errors may reinforce one another. The selected AI-only comparison
does not provide human confirmation, and candidate-selection bias and
correlated judging errors remain unresolved. Expert-reviewed gold sets
and operational validation are future work. In a future human review,
visible AI suggestions may anchor judgments; a single reviewer must not
be represented as a reliability study.

Short utterances have no sampled image candidates under the inherited
rule. Reused representative images can omit changed visual details.
ASR errors, diarization errors, image interpretation errors, entity
merging, and citation granularity can each break the source-to-answer
chain. Temporal provenance does not prove semantic correspondence, and
an LLM-extracted relation is not a verified engineering fact.
The concise \texttt{light2} descriptions are not exhaustive OCR: small
annotations, numeric details, or diagram topology may be omitted even
when an image has been successfully processed.

The completed AI review resolves citation identifiers more consistently
than it establishes source support: all 20 identifier mappings were
affirmative, but none of the 20 source-accuracy judgments was affirmative
and 14 remained unclear. The split protocol improves coverage of bounded
inputs but does not remove shared-model bias, incomplete retrieval, or
semantic ambiguity. The Q12 experience candidate relies on image-derived
descriptions, including two excerpts from the same displayed document;
neither exact quotation validation nor a source-linked graph relation
confirms the engineering interpretation. The CQ prototype is available
only for the image-informed $M_2$ stage and has not been compared across
conditions or stages.

The two-phase review is intended to keep reference construction ahead of
evaluated-answer inspection. Small development runs used to check
implementation do not provide an untouched external test set. Any
development exposure or protocol adaptation affecting the case study
must be disclosed when results are added.

\section[Open Problems and Longer-Term Agenda]{Open Problems and\\Longer-Term Agenda}
\label{sec:future-work}
The two-meeting prototype is an initial unit of investigation, not a
demonstration of sustained organizational memory. The longer-term aim
is an ecosystem in which practitioners can revisit experience, discover
transferable know-how, and reinterpret lessons for current work.
Realizing this aim requires methodological development together with
accumulated field practice along the following directions
(Fig.~\ref{fig:vision-roadmap}).

\subsection{Growing an ontology along the repair-design process}
\label{sec:ontology-growth}
The two meetings studied here belong to the stage of the repair-design
workflow in which the deterioration of existing structures is surveyed
on site. Of the five experience perspectives (Section~\ref{sec:perspectives}),
the separate synthesis yielded an experience candidate only for Q12,
which concerns current field-survey experience, observed deterioration,
and causes (Section~\ref{sec:cq-synthesis}). Thus, for the
organizational experience that the CQs are ultimately intended to
capture, only Q12 yielded a
candidate, and that candidate remains AI-provisional. A plausible
explanation is the position of the recorded meetings in the workflow:
they precede the
stages in which survey results are consolidated, deterioration states
are confirmed, and causes are identified. Because every Q11--Q15 context
was partially omitted, however, the four unknown outputs remain
consistent with, but do not establish, the absence of the corresponding
experience in $M_1$ and $M_2$.

The present prototype supplies no domain-specific entity or relation
schema; graph construction relies on the libraries' default extraction
with Japanese output. Future work will grow a domain ontology as the
project advances through deterioration confirmation and cause
identification, so that Q11, Q13, Q14, and Q15 can also be answered
from source-grounded evidence. Candidate concepts include structures
and members, observed damage and deterioration states, inspection
evidence, presumed and confirmed causes, applicable standards and
manuals, design judgments, and repair methods, linked by relations such
as \emph{observed in}, \emph{indicates}, \emph{caused by},
\emph{governed by}, and \emph{addressed by}. The ontology should be
revised from field evidence and practitioner review rather than fixed
in advance. A staged pipeline from controlled vocabularies and metadata
schemas through taxonomies and thesauri to ontologies and knowledge
graphs, validated against competency questions, offers one route for
such growth~\cite{talisman2026ontologypipeline}. Each concept and relation should record the stage at which
it was introduced, so that applying a later schema to an earlier meeting
is reported as reinterpretation rather than as knowledge available at
that cutoff (Section~\ref{sec:temporal}).

Q15 deserves particular attention. It concerns experience extending from
identifying the cause of damage to selecting repair methods, including
the distinction between symptomatic repair of the damage itself and
cause-directed repair of its underlying mechanism. Such experience links
field observations, diagnostic logic established in manuals and
practice, and method choices across several meetings and process stages;
it is unlikely to be recovered from a single retrieved passage. Q15 is
therefore both an opportunity and a challenge for meeting intelligence:
an opportunity to discover new knowledge within organizational
experience, such as recurring damage--cause--method patterns across
meetings or projects, and a challenge because these chains are long,
may be partly tacit or left unspoken, and must be traced across stages
without violating temporal admissibility. Any pattern discovered in this
way is a hypothesis to be validated by experienced engineers
(Section~\ref{sec:expert-gold}), not an established lesson.

\subsection{Multi-year workflows and shared long-term memory}
A target setting is a large project continuing for five years, during
which meetings, technical documents, decisions, and team membership
change. Business Process Model and Notation (BPMN) could provide an
explicit, consistent workflow connecting activities, responsibilities,
review checkpoints, and their evidence. Research is needed to associate
meeting records with process instances and to version the workflow as
work evolves, retaining a stable process backbone without imposing
identical procedures on different project contexts.

Shared long-term memory should preserve the history of observations,
decisions, revisions, and unresolved disagreements, rather than only
the latest generated summary. Incoming members should be able to
recover both a decision and why it was reasonable when made.
This requires persistent source identifiers, versioned evidence and
interpretations, retention policies, and appropriate access rights,
together with metadata coordinated across the repositories that hold
recordings, documents, and graphs~\cite{olesenbagneux2025metadata}.
Here, long-term memory means a maintained organizational evidence
resource, not an enlarged model context window or assumed retention
in model parameters. Its scalability and usefulness over a five-year
horizon remain to be tested.

\subsection{Cross-project diversity and transferable know-how}
Cross-project retrieval should expose differences as well as
similarities in assets, operating conditions, standards, work processes,
and organizational constraints. A research task is to identify which
recorded observations, failure mechanisms, review rationales, and
process improvements can inform work across project boundaries.

Similarity alone does not establish transferability. Retrieved
experience should retain its original context, assumptions, and
limitations; a proposed application should state what is shared, what
differs, and what requires local verification. Cross-project search
therefore needs context-sensitive retrieval and practitioner assessment
of reuse candidates, not indiscriminate merging into one graph.
Project-specific confidentiality and evidence-availability cutoffs
must remain enforceable across the shared resource. If agents later
mediate such retrieval, architectures for governed agent ecosystems with
discovery, trust, and policy enforcement~\cite{broda2026agenticmesh}
could help maintain these boundaries; autonomous agents remain outside
MVP v0.1.

\subsection{Access across information granularities}
Users should be able to navigate from a project or meeting overview
to a particular utterance and the corresponding projected-screen
frame, and back to the surrounding discussion. Meeting-level access
provides orientation, utterance-level access exposes the wording and
speaker context, and frame-level access permits inspection of the
visual material. These are complementary evidence views, not
interchangeable retrieval units.

Future methods should preserve links and time alignment across these
levels while making the granularity of each retrieved item explicit.
Evaluation should examine whether users can locate and verify the
needed evidence efficiently, rather than judging accessibility solely
by chunk-level retrieval scores.

\subsection{Three-generation technical succession}
An organizational ecosystem should connect junior, mid-career, and
senior practitioners as three interacting career cohorts. A central
challenge is to articulate knowledge that underpins organizational
competitiveness, including the reasoning, exceptions, and practical
cues that may remain tacit in routine work. Source-grounded retrieval
could support mentoring and joint review, but cannot substitute for
dialogue or establish that tacit expertise has been fully codified.

Learning from a past lesson also requires reconsidering it under
current standards, technologies, and field conditions. Historical
reconstruction should remain distinct from contemporary
reinterpretation: a new recommendation must not be presented as
something already known at an earlier meeting cutoff. Practitioners
should review and record the rationale for retaining, adapting, or
rejecting an inherited lesson, while protecting proprietary know-how.

\subsection{Accumulating methodology and field practice}
These directions call for longitudinal, multi-project studies embedded
in actual workflows. Alongside retrieval and source-support measures,
future evaluation should examine evidence-verification effort,
contextually appropriate reuse, handover comprehension, and the
maintenance burden of the shared memory. Independent review and
documented unsuccessful transfers are important for distinguishing
useful learning from plausible but unsuitable advice.
The methodological challenge is to accumulate auditable cases and
revise the workflow, knowledge representations, and review practices
through field use. Neither retrieval nor graph growth alone demonstrates
intergenerational succession, organizational learning, or lasting
competitive benefit.

\twocolumn[{%
\begin{minipage}{\textwidth}
\begin{figure}[H]
\centering
\includegraphics[width=0.95\linewidth]{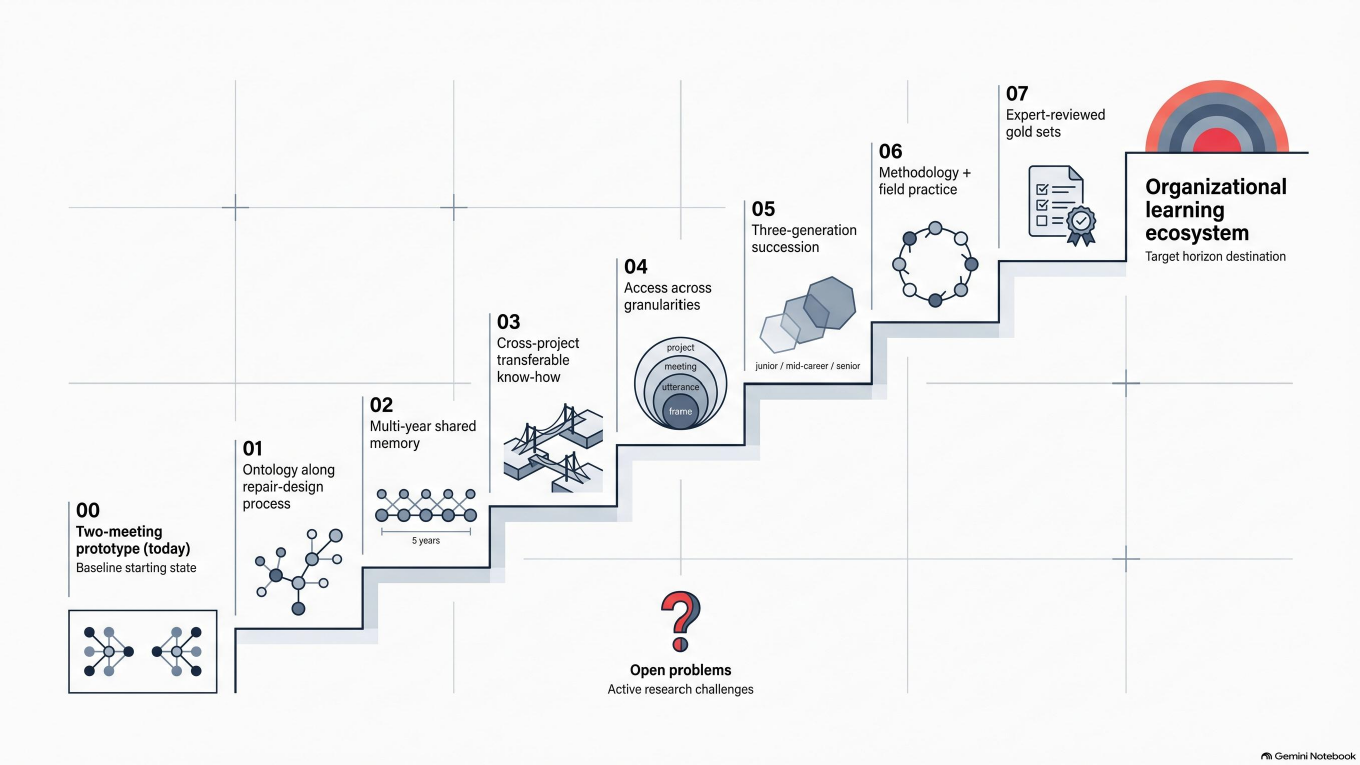}
\caption{Conceptual roadmap for Section~\ref{sec:future-work}. Starting
from the present two-meeting prototype (00), the steps correspond to
Sections~\ref{sec:ontology-growth}--\ref{sec:expert-gold}: ontology growth
along the repair-design process (01), multi-year shared memory (02),
cross-project transferable know-how (03), access across information
granularities (04), three-generation succession (05), accumulated
methodology and field practice (06), and expert-reviewed gold sets (07),
toward an organizational learning ecosystem (Section~\ref{sec:ecosystem}). The ordering is illustrative,
not a schedule; every step remains an open research problem.}
\label{fig:vision-roadmap}
\end{figure}
\end{minipage}\par\medskip
}]

\subsection{Expert-reviewed gold sets for operational validity}
\label{sec:expert-gold}
Human evaluation is deferred to a future phase focused on improving
operational validity. Experienced practitioners should construct a
gold set by reviewing original utterances, projected frames, and
surrounding project context, rather than accepting AI candidates as
correct. The set should cover diverse project phases, experience
perspectives, and evidence granularities, including cases missed by
candidate extraction and cases where evidence is insufficient.

Reference construction should precede exposure to evaluated answers,
respect each historical cutoff, and document uncertainty, disagreements,
and their adjudication. Expert assessments can then examine both
source support and whether retrieved lessons are useful and appropriate
for actual review, handover, and reuse tasks. Comparing provisional AI
judgments with this gold set should identify systematic errors and
guide improvements to retrieval, annotation criteria, and the review
workflow. No such expert-reviewed gold set or validation result is
claimed in the present AI-only pilot.

\subsection{Organizational learning ecosystem}
\label{sec:ecosystem}
As shown in Fig.~\ref{fig:vision-roadmap}, we expect that addressing
the eight open problems, from the present prototype (00) to
expert-reviewed gold sets (07), and sustaining this effort over the
long term can foster an ecosystem for organizational learning.
The destination in Fig.~\ref{fig:vision-roadmap} appears on a distant
horizon, yet it evokes a rising sun that marks the dawn of a society in
which engineering expertise is passed on. It also evokes the cross-section
of a large tree, whose annual rings record how know-how thickens as
experience is learned from year after year. We believe that engaging
with this long-term agenda as a whole will move organizational learning
forward with strength.

\section{Conclusion}
\label{sec:conclusion}
This prototype specifies an auditable process for incremental meeting
RAG using prepared utterances, direct image ingestion, stage-specific
indices, bounded evidence review, and a separate experience-synthesis
output. PJ01 demonstrated completion of the planned two-meeting,
two-condition workflow and exposed a gap between identifier resolution
and source support. A separate Q11--Q15 synthesis produced one
AI-provisional candidate and four unknown outputs under partially
omitted contexts. These observations inform the prototyping methodology;
they do not establish retrieval superiority, valid organizational
experience, or practical benefit. Operational validity requires
expert-reviewed references and independent human assessment.
Cross-project retrieval, parameter
adaptation, autonomous self-improvement, and deployment decisions are
outside MVP v0.1. Section~\ref{sec:future-work} sets out a longer-term
agenda: growing a domain ontology along the repair-design process so that
the remaining CQs, particularly damage--cause--method reasoning, can be
answered from source-grounded evidence (Section~\ref{sec:ontology-growth});
multi-year shared memory; cross-project reuse; and
intergenerational technical succession, to be developed and assessed
through sustained field practice.

\appendix
\section{\texorpdfstring{Reproducibility and\\Availability}{Reproducibility and Availability}}
Engineering work for managers of structures and facilities entails
confidentiality obligations. We explore how accumulating day-to-day engineering
experience can reveal knowledge worth passing on and sustain an
organizational learning ecosystem based on the DIKW cycle. We withhold
project records (including recordings and original frames), raw outputs,
location and structure names, and information about asset managers.

The prototype uses open-source components and runs on a standalone PC
without relying on corporate information systems or proprietary corporate
intellectual property. Its research code is not publicly available.
Release requires separate review of permissions, confidentiality, and
anonymization. Manifests, local outputs, and checkpoints support auditing
and recovery. Source files and images are hashed; answer reviews are bound
to question, reference, and answer hashes. Revising references after
answer generation requires a separate evaluation that preserves the
frozen run.

\section{Supplementary Material B: CQ-Oriented Triple Extraction}
\label{app:cq-triples}
This supplementary section reports a CQ-oriented triple-extraction
case study over the frozen PJ02-M4 v0.2.1 vocabulary-controlled
multimodal graph. The study does not modify the PJ01 snapshots.
Extraction and model-assisted review were completed within the
specified scope; expert validation and integration into answer
generation remain pending.

\subsection{Definition and candidate extraction}
We distinguish four \emph{Base CQs} (Q11--Q14), concerning lessons
from design standards, site investigations, quality-related problems
and responses, and the rationale for standard processes, from one
\emph{Deep CQ} (Q15). Q15 builds on the damage--cause extraction
research in \texttt{damage\_cause\_encoder} and its related ontology,
and extends the case study to evidence-linked repair methods and
selection reasons. This distinction describes the questions' research
roles; satisfying a Base CQ is not a prerequisite for assessing Q15.

For Q11--Q15, the procedure defines required relation
patterns using the controlled predicates \texttt{caused\_by},
\texttt{accelerated\_by}, \texttt{related\_to},
\texttt{addressed\_by}, \texttt{selected\_because},
\texttt{based\_on}, \texttt{applies\_to}, and
\texttt{observed\_in}. A separate \texttt{belongs\_to} relation
records a proposed cause-category assignment; it is not one of the
eight extraction predicates. For example, the Q15 core links a
damage state to a cause, the same state to a method, and that method
to its selection reason. Context, state, cause or rationale, and
history or evidence adapt the E/S/C/H distinction in the existing
damage-cause ontology work to meeting records.

Two complementary paths were evaluated. Path A examines existing graph
edges and their source chunks. Path B re-extracts candidates from
utterances and associated frame descriptions using a local language
model and meeting-specific extraction and exclusion rules. These
restrictions adapt the controlled-relation and skip-rule approach of
the existing damage-cause encoder; they do not establish that its
reported performance transfers to meeting data. Repeated triples
retain their multiple evidence references when deduplicated. Initial
extraction includes broader CQ-related \texttt{related\_to} candidates
without requiring a complete CQ chain. Evidence from multiple utterances
is recorded as separate source-linked quotations.

\subsection{Mapping, sufficiency, and connection}
Each candidate must have traceable evidence. A separate local-model
pass proposes a required slot and direction only when the evidence
supports its roles and relation; otherwise the broader association
remains unmapped. A model-proposed mapping is not independently
verified and is not sufficient for CQ assessment. Because the existing
knowledge graph is undirected, its endpoint ordering alone cannot
establish causal direction. Mere co-occurrence or an invalid relation
is not evidence for \texttt{related\_to}.
An exact quotation checks that a string occurs in a source, not that
the asserted relation is correct. A match can occur only in a metadata
header rather than utterance content. Both uncorrected and normalized
ASR remain transcriptions rather than original audio; generated frame
descriptions likewise require checks against original frames.

Per-CQ pattern coverage is reported separately from coverage of
connected chains involving the same documented case. A complete
evidence-linked core chain is a provisional answerable result; a
documented core pattern without a complete chain is a candidate;
otherwise the outcome is unknown. Optional patterns are reported
separately. These statuses use different criteria from the earlier
v0.2.1 experience-synthesis statuses and are not directly comparable
as accuracy measures. Results are displayed separately for the
four Base CQs and the single Deep CQ; their different pattern
denominators do not justify a single pooled performance score.

\subsection{Case-study results and lessons}
Path A processed 1,299 source chunks and 4,227 of 18,654 graph edges
whose endpoints appeared in the same saved chunk. Its 688 proposals
included 58 that passed the implemented quotation and endpoint
checks; these yielded 42 deduplicated related candidates and 19
typed-mapping candidates. The remaining 14,427 edges were outside
that lexical filtering scope, and 10 chunks reached the proposal
limit. Path B processed 1,541 saved chunks but produced no model
proposals. This outcome does not establish that the unprocessed
edges or meeting contain no relevant relations, nor does it measure
recall.

A limited user review covered four priority typed candidates, not the
full candidate set. Three were considered meaningful candidates and
one was not adopted for its proposed slot. Applying the existing
conservative pattern matcher to the selected reviewed inputs yielded
one confirmed required slot out of three for Q12 and for Q13; the
other required-slot counts were zero of three for Q11 and Q15 and
zero of two for Q14. Q13 was a candidate and the other CQs remained
unknown. For Q15, the user confirmed a \texttt{related\_to}
association, but no required typed candidate was submitted to this
strict assessment. These outcomes neither prove relation absence
nor establish an answerable connected chain.

Two local judges assessed the same candidates against ASR text and
generated frame descriptions: Qwen2.5 7B Instruct Q4\_K\_M and
Qwen3 32B. The unit was a triple--CQ assignment, so a triple could
contribute more than once: 19 typed candidates formed 21 assignments
and 42 related candidates formed 56 assignments. Both judges
completed all 77 assignments. For the relation axis, Qwen2.5
labelled 14 of 21 typed assignments supported, one not supported,
and six uncertain; Qwen3 labelled 20 supported and one not
supported. Their relation labels agreed on 13 of 21 typed and
25 of 56 related assignments, including agreements on uncertainty.
These are model-to-model agreements, not accuracies against a gold
standard. Candidate-level cause-category labels were unavailable, so
category consistency was not evaluated. Neither judge inspected
original audio or frames.

Qwen3 is designated as the primary AI judge for subsequent CQ
assessment, but it is also the extraction model; Qwen2.5 is a
different model in the same family. Neither supplies independent
human ground truth. A user-reviewed priority candidate and a model
judgment disagreed, illustrating why automated support must not
override recorded human review or establish CQ sufficiency. The
case study highlights the need to distinguish broad association
from typed evidence, textual matching from source truth, and
individual patterns from same-case connected chains.

The CQ assessment is represented as a separate, provenance-bearing
overlay rather than an in-place mutation of the frozen graph. This
overlay has not been connected to or evaluated in answer generation,
and the candidate JSON records have not been validated as conforming
RDF serializations. Arbitrary triples, normalization of image
descriptions, cause-category annotation, independent expert
assessment, and broader generalization remain future work.

\section{Supplementary Material C: Incremental Accumulation from M4 to M5}
\label{app:m4-m5-increment}
This supplementary case study examines whether adding a second meeting
increases graph structure and CQ-oriented candidate coverage, and whether
those increases can be interpreted as validated organizational experience.
The PJ02-M4 vocabulary-controlled graph was frozen and copied before PJ02-M5
was appended. Neither the frozen M4 snapshot nor the PJ01 snapshots were
modified.

\subsection{Incremental protocol and structural change}
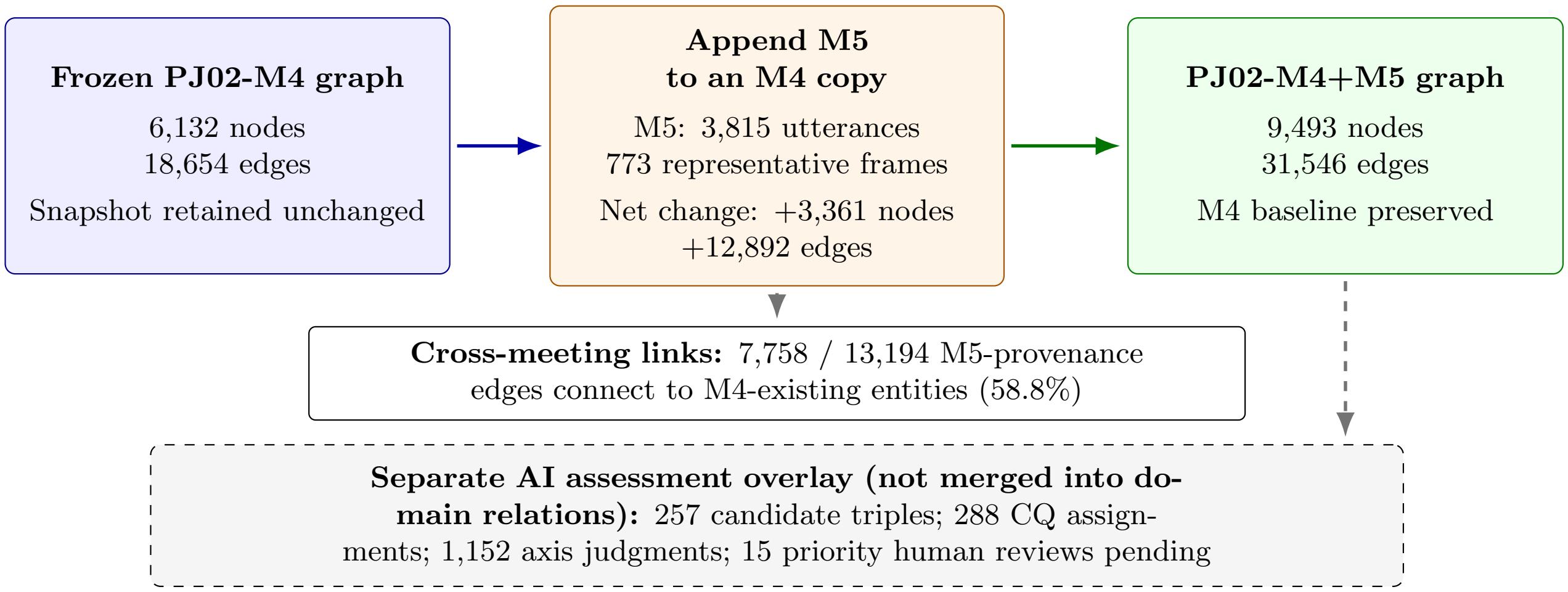
\begin{figure*}[t]
\centering
\resizebox{\textwidth}{!}{\input{figures/Fig_CQ_Increment_M4_M5}}
\caption{Incremental graph construction from the frozen PJ02-M4 snapshot to
PJ02-M4+M5. Node and edge deltas are net structural changes. The
M5-provenance edge count is a separate attribution measure. The Qwen3
assessment is stored in a separate overlay and does not convert proposed
relations into validated facts.}
\label{fig:cq-increment-m4-m5}
\end{figure*}

PJ02-M5 contributed 3,815 ASR utterances and 773 representative frames.
The same vocabulary-controlled pipeline was used to append M5 to a copy of
the M4 graph. Figure~\ref{fig:cq-increment-m4-m5} summarizes the graph
increment and separates the subsequent AI assessment overlay from the
domain graph.

The frozen M4 graph contained 6,132 nodes and 18,654 edges. The combined
M4+M5 graph contained 9,493 nodes and 31,546 edges, a net increase of
3,361 nodes and 12,892 edges, with no removals. Of 13,194 edges carrying
M5 provenance, 7,758 connected to entities already present in M4
(58.8\%). The provenance count and net edge increase measure different
quantities and should not be added together. Semantic entity merging was
not assessed; graph growth therefore does not establish that the added
nodes represent distinct concepts or validated knowledge.

\subsection{CQ candidate increment}
Path A produced 42 related and 19 mapped candidates for M4, compared with
172 related and 85 mapped candidates for M4+M5. In the combined output,
133 related candidates and 65 mapped candidates had M5 evidence. These
are evidence-linked extraction proposals, not counts of newly validated
relations. The extraction did not establish the complete Q15 chain:
five Q15 mapped assignments were present (four cause-related and one
method-related), while no \texttt{selected\_because} candidate was
extracted.

\subsection{AI-as-Judge assessment}
Qwen3 32B assessed one triple--CQ assignment per unit. There were 288
assignments (87 mapped and 201 related), each rated on subject, object,
relation, and CQ relevance, for 1,152 axis-level judgments. All 288 units
completed without failure in approximately eight minutes, as observed in
the local run. The judge used the same model digest as triple extraction;
the results are therefore a model self-assessment, not an independent
evaluation or an accuracy estimate.

\begin{table*}[t]
\centering
\small
\caption{Qwen3 judgments by candidate group and assessment axis. Counts
are assignments, not unique triples or accuracy scores.}
\label{tab:m4-m5-qwen3-judgments}
\begin{tabular}{llrrr}
\toprule
Candidate group & Axis & Supported & Not supported & Uncertain \\
\midrule
All (288) & Subject & 213 & 9 & 66 \\
 & Object & 214 & 10 & 64 \\
 & Relation & 194 & 44 & 50 \\
 & CQ relevance & 127 & 15 & 146 \\
\addlinespace
Mapped (87) & Subject & 71 & 3 & 13 \\
 & Object & 70 & 4 & 13 \\
 & Relation & 67 & 6 & 14 \\
 & CQ relevance & 59 & 0 & 28 \\
\addlinespace
Related (201) & Subject & 142 & 6 & 53 \\
 & Object & 144 & 6 & 51 \\
 & Relation & 127 & 38 & 36 \\
 & CQ relevance & 68 & 15 & 118 \\
\bottomrule
\end{tabular}
\end{table*}

The results show where the model considered individual candidate components
supported, not whether a candidate is true or a CQ is satisfied. In
particular, the 127 supported relation judgments among related assignments
do not establish a complete same-case chain. Fifteen priority assignments
were designated for human review, but none has been adjudicated; human
confirmation is deferred to future work. Original audio and frames were
not re-evaluated as part of this Judge pass.

\subsection{Separate assessment overlay and lessons}
The 257 candidate triples, 288 CQ assignments, and 1,152 axis judgments
were represented in a separate GraphML/JSON assessment overlay linked to
the source graph by candidate and edge references. Each judgment retains
its axis, label, rationale, unit and prompt provenance, and model digest.
All judgments are marked provisional; the 15 priority assignments remain
pending human review. Hash checks confirmed that both the M4 baseline and
the M4+M5 core graph snapshot were unchanged by overlay creation.

This separation prevents AI support labels from becoming domain predicates
or CQ-satisfaction assertions. The experiment demonstrates measurable
structural and candidate growth, but not a corresponding increase in
validated experience: same-digest self-assessment, absent human
adjudication, unresolved entity identity, and the missing Q15 selection
rationale prevent that conclusion. Future work should prioritize
independent human adjudication and evidence-chain assessment before
integrating these candidates into answer generation.

\begingroup
\makeatletter
\renewcommand{\@openbib@code}{\setlength{\itemsep}{3pt}\setlength{\parsep}{0pt}}
\makeatother
\bibliographystyle{unsrt-two-authors}
\bibliography{meet_rag_anything_mvp_v03_2026}
\endgroup
\end{document}

%% file: figures/Fig_Meet_Retrospective_Temporal.tex
\begin{tikzpicture}[
  x=1cm,y=1cm,
  font=\small,
  outer sep=0pt,
  >=Latex,
  source/.style={draw,rounded corners=2pt,fill=blue!6,
    text width=3.0cm,minimum height=0.7cm,align=center},
  review/.style={draw,rounded corners=3pt,line width=0.7pt,
    text width=5.8cm,minimum height=2.1cm,align=center,inner sep=6pt},
  flow/.style={->,line width=0.9pt,shorten <=1pt,shorten >=1pt}
]
  \path[use as bounding box] (0,-0.583) rectangle (15.8,7.3);
  \node[anchor=west,font=\small\bfseries] at (0.3,7.0)
    {Meeting data as an explicit time series};
  \node[source] (m1) at (3.7,6.1)
    {$M_1$\\utterances + frames};
  \node[source] (m2) at (11.1,6.1)
    {$M_2$\\utterances + frames};
  \node[draw,dashed,fill=gray!8,text=black!60,align=center,
    minimum width=1.5cm,minimum height=0.7cm] at (14.4,6.1)
    {Future\\meetings};
  \draw[flow] (0.5,5.25) -- (15.4,5.25)
    node[below right,font=\footnotesize] {time};
  \foreach \x/\n in {3.7/1,11.1/2} {
    \fill (\x,5.25) circle (2pt);
    \draw[densely dashed,black!45] (\x,5.55) -- (\x,4.65);
    \node[above right,font=\footnotesize] at (\x,5.25)
      {$\tau_{\n}$: end of $M_{\n}$};
  }
  \node[review,fill=blue!5,draw=blue!65!black,below=1.569cm of m1] (r1) {
    \textbf{(a) After $M_1$}\\
    \textbf{Prior-experience review}\\[4pt]
    History: $H_1=\{M_1\}$\\
    Graph $G_1^c$; experience $K_1^c$\\[4pt]
    Exclude $M_2$ and later meetings
  };
  \node[review,fill=green!5,draw=green!45!black,below=1.569cm of m2] (r2) {
    \textbf{(b) After $M_2$}\\
    \textbf{Whole-project review}\\[4pt]
    History: $H_2=\{M_1,M_2\}$\\
    Graph $G_2^c$; experience $K_2^c$\\[4pt]
    Exclude meetings later than $M_2$
  };
  \draw[flow,blue!65!black] (3.7,5.15) -- (r1.north);
  \draw[flow,green!45!black] (11.1,5.15) -- (r2.north);
  \node[fill=white,text=red!65!black,align=center,
    font=\footnotesize,text width=3.5cm] at (7.4,6.1)
    {No future-information leakage\\$a(e)\leq\tau_t$ at stage $t$};
  \node[draw,rounded corners=3pt,fill=orange!7,align=center,
    text width=13.0cm,minimum height=0.9cm,inner sep=5pt,
    below=0.4173cm of r1.south,xshift=3.7cm] (metrics) {
    \textbf{Evaluate each condition $c\in\{\mathrm{T},\mathrm{V}\}$ separately}\\[2pt]
    Graph: added/removed nodes and edges\\
    Experience: human-validated gains $K_{\mathrm{gain}}^c$ and losses $K_{\mathrm{loss}}^c$
  };
  \draw[flow] (r1.south) -- (r1.south |- metrics.north);
  \draw[flow] (r2.south) -- (r2.south |- metrics.north);
\end{tikzpicture}

%% file: figures/Fig_CQ_Increment_M4_M5.tex
\begin{tikzpicture}[
  font=\small,
  >=Latex,
  card/.style={draw,rounded corners=3pt,align=center,
    minimum height=2.7cm,text width=3.8cm,inner sep=7pt},
  baseline/.style={card,fill=blue!7,draw=blue!55!black,
    text width=4.2cm},
  increment/.style={card,fill=orange!9,draw=orange!65!black,
    text width=4.3cm},
  combined/.style={card,fill=green!7,draw=green!50!black,
    text width=4.1cm},
  flow/.style={->,line width=1pt,shorten <=2pt,shorten >=2pt},
  sidecar/.style={draw,dashed,rounded corners=3pt,fill=gray!8,
    align=center,text width=12.8cm,minimum height=0.9cm,inner sep=6pt}
]
  \path[use as bounding box] (0,0) rectangle (16.2,6.1);
  \node[baseline] (m4) at (2.2,4.45) {
    \textbf{Frozen PJ02-M4 graph}\\[4pt]
    6,132 nodes\\
    18,654 edges\\[3pt]
    Snapshot retained unchanged
  };
  \node[increment] (append) at (8.0,4.45) {
    \textbf{Append M5 to an M4 copy}\\[4pt]
    M5: 3,815 utterances\\
    773 representative frames\\[3pt]
    Net change: +3,361 nodes\\
    +12,892 edges
  };
  \node[combined] (m45) at (14.0,4.45) {
    \textbf{PJ02-M4+M5 graph}\\[4pt]
    9,493 nodes\\
    31,546 edges\\[3pt]
    M4 baseline preserved
  };
  \draw[flow,blue!65!black] (m4.east) -- (append.west);
  \draw[flow,green!45!black] (append.east) -- (m45.west);

  \node[draw,rounded corners=2pt,fill=white,align=center,
    text width=9.6cm,minimum height=0.72cm,inner sep=4pt] (cross) at (8.0,2.05) {
    \textbf{Cross-meeting links:} 7,758 / 13,194 M5-provenance edges
    connect to M4-existing entities (58.8\%)
  };
  \draw[flow,black!55] (append.south) -- (cross.north);

  \node[sidecar] (judge) at (8.0,0.55) {
    \textbf{Separate AI assessment overlay (not merged into domain relations):}
    257 candidate triples; 288 CQ assignments; 1,152 axis judgments;
    15 priority human reviews pending
  };
  \draw[flow,dashed,black!55] (m45.south) -- (m45.south |- judge.north);
\end{tikzpicture}